\documentclass[letterpaper]{article} 
\usepackage{aaai2027}
\usepackage[hyphens]{url}  
\usepackage{graphicx} 
\usepackage{natbib}  
\usepackage{caption} 
\usepackage{algorithm}
\usepackage{algorithmic}

\usepackage{newfloat}
\usepackage{listings}
\DeclareCaptionStyle{ruled}{labelfont=normalfont,labelsep=colon,strut=off} 
\floatstyle{ruled}
\newfloat{listing}{tb}{lst}{}
\floatname{listing}{Listing}

\usepackage{booktabs}

\usepackage{amsmath}
\usepackage{amssymb}
\usepackage{amsthm}
\usepackage[switch]{lineno}

\theoremstyle{plain}
\newtheorem{proposition}{Proposition}

\theoremstyle{definition}
\newtheorem{definition}{Definition}

\theoremstyle{remark}

\newtheorem*{theorem*}{Theorem}
\newtheorem*{proposition*}{Proposition}
\usepackage{subfig}

\usepackage{booktabs}    

\usepackage{multirow}    
\usepackage{array}       

\title{L-TSF: A Time Series Forecasting Model Designed via Logical Reasoning}

\title{L-TSF: A Time Series Forecasting Model Designed via Logical Reasoning}

\author{
    Jianqi Zhang\textsuperscript{\rm 1,2},
    Xingyu Zhang\textsuperscript{\rm 1,2},
    Zeen Song\textsuperscript{\rm 3},
    Fanjiang Xu\textsuperscript{\rm 1},
    Wenwen Qiang\textsuperscript{\rm 1}\corresponding
}

\affiliations{
    \textsuperscript{\rm 1}National Key Laboratory of Space Integrated Information Systems,\\
    Institute of Software, Chinese Academy of Sciences, Beijing, China\\
    \textsuperscript{\rm 2}University of Chinese Academy of Sciences, Beijing, China\\
    \textsuperscript{\rm 3}Digital-Intelligent Operations Center, Guizhou Power Grid Co., Ltd., Guizhou, China\\
    jluzhangjianqi@163.com, xingyuzhang@mails.ucas.ac.cn, zeensong@qq.com\\
    fanjiang@iscas.ac.cn, qiangwenwen@iscas.ac.cn
}

\begin{document}

\maketitle

\begin{abstract}
  Deep learning has substantially advanced time series forecasting (TSF), yet the properties that support generalization beyond the observed training windows remain insufficiently characterized. We revisit TSF from a logic-inspired perspective and introduce a TSF Logic System that organizes forecasting hypotheses, data domains, empirical validity, and preferences over model adaptation. This formulation motivates three design properties: Syntactic Expressiveness, Empirical Validity, and Atomic Irreducibility. They respectively require a hypothesis space capable of representing accurate forecasters, a learned model that satisfies a prescribed empirical-risk criterion, and an adaptation support that avoids unnecessary trainable degrees of freedom. Based on this perspective, we propose Logic-inspired Time Series Forecasting (L-TSF), an LLM-based forecasting framework with a three-phase training procedure. L-TSF first performs full-parameter fine-tuning, then estimates the sensitivity of individual backbone parameters using Zero-out Loss Difference (ZLD), and finally retrains only the selected backbone parameters together with the input and output modules while freezing the remaining parameters. To make parameter selection scalable, we approximate the exact ablation-induced loss difference through a Taylor expansion and stabilize the resulting online estimates using an exponential moving average. Extensive experiments fully validate the effectiveness of our proposed method.
\end{abstract}

\section{Introduction}
Time series forecasting (TSF) plays an essential role in numerous real-world domains, such as energy scheduling \cite{boussif2024improving,novo2022planning}, traffic management \cite{fang2023stwave+,wang2022st}, and weather forecasting \cite{abhishek2012weather,karevan2020transductive}. Although recent deep forecasting models have achieved strong predictive performance, the principles that govern their behavior beyond the observed training windows remain less well understood. This motivates the following question:
\begin{center}
\emph{What properties should a TSF model possess to support reliable generalization to unseen forecasting instances?}
\end{center}

TSF models are learned from a finite set of historical input-target pairs but are evaluated on future samples that were not observed during training. Standard empirical risk minimization encourages agreement with the training data, but it does not uniquely determine which of the many training-compatible hypotheses should be preferred. Highly parameterized models can represent multiple solutions with similar training errors but different behavior on unseen samples. Understanding generalization, therefore, requires considering not only whether a model fits the observed data, but also how the hypothesis space is constructed and how a preferred hypothesis is selected from the empirically valid candidates.

We study this issue from a logic-inspired perspective. Forecasting can be viewed as a form of abductive model selection: historical observations provide the available evidence, while a learned forecasting hypothesis specifies a rule for predicting the future. Inspired by abstract model theory \cite{barwise1985model} and preferential reasoning \cite{shoham1987nonmonotonic}, we represent TSF using the system: 
\begin{equation}
\mathcal{L}_{\mathrm{TSF}}
=
\langle
\Phi,
\mathcal{M},
\models,
\preceq,
\mathcal{C}
\rangle,
\end{equation}
where $\Phi$ denotes the forecasting hypothesis space, $\mathcal{M}$ denotes the set of data domains, $\models$ defines empirical validity under a prescribed prediction-error tolerance, $\preceq$ specifies a preference relation over trainable adaptation supports, and $\mathcal{C}$ measures the corresponding adaptation complexity.

This formulation motivates three properties. First, Syntactic Expressiveness requires $\Phi$ to contain at least one hypothesis capable of reaching the prescribed empirical-risk level. Second, Empirical Validity requires the selected forecasting model to satisfy this risk criterion on the observed training data. Third, Atomic Irreducibility introduces a preference for adaptation supports that avoid unnecessary trainable components while retaining empirical validity. This third property follows the general intuition of Occam's Razor \cite{blumer1987occam}: when multiple hypotheses explain the observed data comparably well, restricting unnecessary degrees of freedom provides a useful inductive preference. These properties should be understood as principles for organizing model design and selection rather than as unconditional sufficient conditions for optimal test-domain performance.

The emerging paradigm of LLM-based time series forecasting (LLM4TSF) provides a useful setting in which to study these properties. Patch-based representations allow time-series segments to be processed through sequence-modeling interfaces developed for pretrained language models \cite{zhou2023one}. Recent methods have consequently adapted LLMs to forecasting through prompting, reprogramming, or parameter optimization \cite{liu2024autotimes,zhang2026enhancing,chang2025llm4ts,jin2024time}. The large capacity of an LLM backbone provides an expressive starting point for forecasting, but full-parameter fine-tuning also exposes a large number of task-specific adaptation degrees of freedom. For a particular forecasting dataset, many of these parameter updates may have little influence on the learned prediction objective. Updating all parameters indiscriminately may therefore increase the risk of fitting dataset-specific fluctuations.

A central challenge is that the task-relevant parameters are not known before adaptation. Generic parameter-efficient tuning methods restrict trainable parameters according to a predefined module or low-dimensional parameterization, but such restrictions do not directly indicate which individual backbone parameters are most sensitive to the current forecasting task. This motivates a data-dependent selection mechanism that first observes how the pretrained model adapts to the target data and then identifies the parameters whose perturbation most strongly affects the forecasting loss.

To this end, we propose Logic-inspired Time Series Forecasting (L-TSF), an LLM-based framework that operationalizes the three design properties through a three-phase training procedure. In Phase I, L-TSF performs full-parameter fine-tuning to adapt the input projection, LLM backbone, and forecasting head to the target dataset. This phase produces a task-adapted reference model with low empirical forecasting risk. In Phase II, we introduce Zero-out Loss Difference (ZLD), a score defined by the change in empirical loss caused by setting an individual parameter to zero. ZLD measures the local dependence of the forecasting objective on each parameter and is used to rank the backbone parameters according to their task sensitivity. Because exact parameter-wise ablation is computationally prohibitive for large backbones, we derive a scalable online approximation based on a second-order Taylor expansion and an exponential moving average. In Phase III, L-TSF freezes backbone parameters with low normalized ZLD scores and retrains only the selected backbone parameters together with the input and output modules.

The final model retains the complete backbone during forward computation. L-TSF therefore reduces the trainable adaptation support rather than the inference-time parameter count. The objective is not to claim that the selected parameters form a globally minimal neural subnetwork, but to restrict task-specific optimization to parameters that exhibit stronger sensitivity to the forecasting loss. Experiments on real-world TSF benchmarks evaluate whether this sensitivity-guided restriction provides a more effective adaptation strategy than updating all parameters or selecting trainable parameters using alternative criteria.

Our main contributions are summarized as follows: \textbf{1)} We introduce a logic-inspired formulation of TSF that jointly represents forecasting hypotheses, data domains, empirical validity, preferences over trainable adaptation supports, and adaptation complexity. This formulation motivates three properties: Syntactic Expressiveness, Empirical Validity, and Atomic Irreducibility. \textbf{2)} We propose L-TSF, a three-phase LLM-based forecasting framework that combines full-parameter task adaptation, data-dependent parameter selection, and selective retraining. The framework restricts the final trainable support while retaining the expressive pretrained backbone. \textbf{3)} We introduce ZLD as an ablation-based parameter-sensitivity metric and derive a scalable Taylor-expansion-based approximation for large models. Experiments on real-world forecasting benchmarks evaluate the accuracy, efficiency, and parameter-selection behavior of the resulting adaptation strategy.

\section{Related Work}
\paragraph{Large Language Models for Time Series.} 
Benefiting from the rapid development of LLM infrastructures, LLM4TSF methods have also seen accelerated progress in recent years. PromptCast \cite{xue2023promptcast} reformulates time series as textual prompts and casts forecasting as a ``sentence-to-sentence'' task. FPT \cite{zhou2023one} fine-tunes LLM parameters so that the model can serve as a universal representation extractor for time series analysis. AutoTimes \cite{liu2024autotimes} adopts an autoregressive token-by-token forecasting paradigm, making TSF more aligned with LLM training and thus improving performance. LLMTime \cite{gruver2023large} explores encoding time series into numerical tokens and demonstrates the scalability of LLMs for time series forecasting. CALF \cite{liu2025calf} applies LoRA-based fine-tuning to align intermediate features between a text LLM branch and a time-series LLM branch, resulting in better forecasting accuracy. $S^2$IP-LLM \cite{pan2024s} combines partial parameter fine-tuning with trend–seasonality decomposition to further enhance forecasting performance. LLM4TS \cite{chang2025llm4ts} introduces a two-stage fine-tuning protocol that gradually activates the language model's capacity for time-series modeling. The success of these methods supports the rationale for employing LLMs in our work. In addition, they typically fine-tune only a small subset of LLM parameters to prevent the model from memorizing excessive redundant patterns \cite{reda2025task}. However, the selection of trainable parameters follows fixed rules, regardless of whether those parameters are truly relevant to forecasting. In contrast, our method first estimates the forecasting relevance of each LLM parameter and then fine-tunes only those with high relevance, thereby further improving predictive performance.

\paragraph{Application of Logical Theory in Deep Learning.} 
Currently, the application of logical theory in deep learning mainly focuses on areas such as length generalization, symbolic reasoning, and visual tasks. For length generalization, \cite{abbe2024generalization} proposes generalization to unseen settings and verifies through theoretical analysis that commonly used models can generalize effectively to unseen data. This achievement promotes the generalization ability of Transformer models in real-world applications. For symbolic reasoning, \cite{boix2023can} and \cite{li2023neuro} significantly enhance the generalization capability of large language models in symbolic reasoning by introducing logic-based templates. In visual tasks, \cite{barbiero2022entropy,tan2024interpret} apply logical rules to image classification tasks, enabling models to focus on a few key areas for reasoning, which strengthens the generalization ability of the models. In this paper, we align the TSF task with the logical framework in \cite{andreka2017universal} and draw insights from the field of logic to devise a solution that enhances the predictive capability of TSF models.

\section{Problem Setting and Logical Analysis}

\paragraph{Problem Setting.}
Given a training dataset $\mathcal{D}_{\mathrm{train}}=\{(X_i,Y_i)\}_{i=1}^{N}$, each input sequence is defined as $X_i=[\mathbf{x}_{i,1},\ldots,\mathbf{x}_{i,T_h}]\in \mathbb{R}^{T_h\times V}$, where $\mathbf{x}_{i,t}\in\mathbb{R}^{V}$ contains the observations of $V$ variables at time step $t$. The corresponding forecasting target is $Y_i=[\mathbf{x}_{i,T_h+1},\ldots,\mathbf{x}_{i,T_h+T_f}]\in \mathbb{R}^{T_f\times V}$. Here, $T_h$ and $T_f$ denote the look-back length and forecasting horizon, respectively. We consider a forecasting model $f_{\theta}: \mathbb{R}^{T_h\times V} \rightarrow \mathbb{R}^{T_f\times V}$, parameterized by $\theta$. Given a historical sequence $X$, the model predicts its future sequence as $f_{\theta}(X)$. Its predictive error is measured by a loss function $\ell(f_{\theta}(X),Y)$, such as the MSE. Standard empirical risk minimization learns the
model parameters by solving
\begin{equation}
\theta^{*}=
\underset{\theta}{\arg\min}
\frac{1}{N}
{\textstyle \sum_{i=1}^{N}} 
\ell\!\left(f_{\theta}(X_i),Y_i\right).
\end{equation}

For the analysis below, we use $m_{\mathrm{train}}$ to denote the empirical distribution induced by $\mathcal{D}_{\mathrm{train}}$, and $m_{\mathrm{test}}$ to denote an unseen evaluation domain. For any data domain $m$, the predictive risk of a forecaster $f$ is defined as
\begin{equation}
\mathcal{R}_{m}(f)
=
\mathbb{E}_{(X,Y)\sim m}
\left[
\ell\bigl(f(X),Y\bigr)
\right].
\end{equation}
Empirical risk minimization controls $\mathcal{R}_{m_{\mathrm{train}}}(f)$, whereas generalization concerns the behavior of the learned forecaster on $m_{\mathrm{test}}$. This distinction motivates a model-selection principle that considers not only training-domain validity but also the structural complexity of the selected forecaster.

\paragraph{Logical Formalization of TSF.}
\label{sec:logical_formalization}
Inspired by abstract model theory \cite{barwise1985model} and preference-based reasoning in non-monotonic logics \cite{shoham1987nonmonotonic,kraus1990nonmonotonic}, we introduce a logic-inspired system for organizing candidate forecasting hypotheses, the domains on which they are evaluated, and the structural preference among empirically valid hypotheses.
\begin{definition} [TSF Logic System]
\label{def:logic_tsf}
The logic-inspired system for TSF is defined as a five-tuple
\begin{equation}
    \mathcal{L}_{\mathrm{TSF}}
    =
    \left\langle
    \Phi,
    \mathcal{M},
    \models,
    \preceq,
    \mathcal{C}
    \right\rangle,
\end{equation}
where $\Phi$ is the syntactic hypothesis space, $\mathcal{M}$ is the
collection of semantic data domains, $\models$ is the predictive
validity relation, $\preceq$ is a structural partial order, and
$\mathcal{C}$ is a structural complexity measure.
\end{definition}
We next explain the role of each component in deep-learning-based TSF.

\textbf{Syntactic Hypotheses and Semantic Domains.}
The hypothesis space $\Phi$ contains the admissible forecasting models considered by the learning procedure. All hypotheses in $\Phi$ share the input-output interface $\mathbb{R}^{T_h\times V}\rightarrow\mathbb{R}^{T_f\times V}$, but may differ in their active structures and parameter configurations. For each $f\in\Phi$, let $\mathcal{S}(f)$ denote its active structural support, such as the set of active parameters, parameter groups, or network components selected by the model. The structural unit used by L-TSF is specified in the method section. The set $\mathcal{M}$ contains the data domains under consideration. Each $m\in\mathcal{M}$ is represented by a distribution over input-target pairs $(X, Y)$. Examples include the empirical training domain $m_{\mathrm{train}}$ and an unseen test domain $m_{\mathrm{test}}$.

\textbf{Predictive Validity.}
The validity relation $\models$ connects a forecasting hypothesis to a data domain. For a fixed tolerance $\epsilon\geq 0$, we say that $f$ is valid in domain $m$, denoted by $m\models f$, if its expected predictive loss does not exceed $\epsilon$:
\begin{equation}
    m \models f
    \Longleftrightarrow
    \mathcal{R}_{m}(f)
    =
    \mathbb{E}_{(X,Y)\sim m}
    \left[
    \ell\bigl(f(X),Y\bigr)
    \right]
    \leq
    \epsilon.
\end{equation}
The tolerance $\epsilon$ determines the required level of predictive fidelity and must be specified without using information from the test domain. Under the empirical training distribution, $m_{\mathrm{train}}\models f$ means that $f$ achieves the prescribed forecasting accuracy on the observed training data.

\textbf{Structural Order and Complexity.}
Predictive validity determines whether a model satisfies the required error tolerance, but it does not distinguish among multiple models that are valid in the same domain. We therefore introduce a structural partial order $\preceq$ over $\Phi$. For two hypotheses $f',f\in\Phi$, we write $f' \preceq f$, if either $f'=f$ or if the active structural support of $f'$ is strictly contained in that of $f$. More precisely, a proper reduction satisfies: 
\begin{equation}
    \mathcal{S}(f')
    \subseteq
    \mathcal{S}(f)
    \quad\text{and}\quad
    \mathcal{S}(f')
    \neq
    \mathcal{S}(f).
\end{equation}
Thus, a proper substructure uses fewer active structural components while preserving the same forecasting input-output interface. The relation concerns structural support rather than the numerical values of retained parameters; parameters associated with a reduced support may be re-optimized. The complexity measure $\mathcal{C}:\Phi\rightarrow\mathbb{R}_{\geq 0}$ quantifies the structural size of a forecasting hypothesis, for example, through its number of active parameters. We assume that $\mathcal{C}$ strictly decreases under every proper structural reduction:
\begin{equation}
    f' \preceq f
    \quad\text{and}\quad
    f' \neq f
    \quad\Longrightarrow\quad
    \mathcal{C}(f')
    <
    \mathcal{C}(f).
\end{equation}

\paragraph{A Structural Principle for Generalization.}
\label{sec:3.3}
Generalization is commonly characterized by the performance of a model on unseen data after it has been learned from a finite training set \cite{mohri2018foundations}. The logical system above does not, by itself, establish a distribution-free guarantee on $m_{\mathrm{test}}$. Instead, it provides an Occam-style model-selection principle: among the hypotheses that adequately explain the observed training data, prefer one with lower structural complexity. This perspective resembles abductive selection in preferential and non-monotonic reasoning, where competing explanations are ordered according to an explicit preference.

Let the set of empirically valid hypotheses be
\begin{equation}
\mathcal{F}_{\mathrm{train}}=\left\{f\in\Phi\mid m_{\mathrm{train}}\models f \right\}.
\end{equation}
We assume that $\mathcal{F}_{\mathrm{train}}$ is non-empty and that
$\mathcal{C}$ attains its minimum over this set. Then we can derive: 
\begin{proposition}
   \label{thm:generalization} 
    A preferred empirically valid hypothesis is any solution to
    \begin{equation}
    \label{eq:opt_problem}
        f^*
        \in
        \underset{f\in\Phi}{\arg\min}
        \ \mathcal{C}(f)
        \quad
        \mathrm{subject\ to}
        \quad
        m_{\mathrm{train}}\models f.
    \end{equation}
    If $\mathcal{C}$ strictly decreases under every proper structural reduction, then every solution $f^*$ to Eq.(\ref{eq:opt_problem}) is structurally irreducible among the hypotheses that are valid on $m_{\mathrm{train}}$.
\end{proposition}
The proof of Proposition~\ref{thm:generalization} is in the Appendix. Proposition~\ref{thm:generalization} formalizes a structural preference among models with comparable empirical validity. It does not claim that the selected model is universally optimal on every possible test domain. Relating this preference to test-domain performance additionally requires that the training and test domains share predictive regularities and that the chosen complexity measure discourages structures that fit incidental patterns in the training data. The proposition yields three properties that guide the design of L-TSF.

\textbf{Condition 1: Syntactic Expressiveness (Feasibility).} The constrained optimization problem in Eq.(\ref{eq:opt_problem}) requires a non-empty feasible set. The hypothesis space must therefore contain at least one forecaster that satisfies the empirical validity criterion: $\exists f\in\Phi$, such that $m_{\mathrm{train}}\models f$. This condition concerns feasibility rather than advocating model capacity for its own sake. If no hypothesis in $\Phi$ reaches the prescribed error tolerance, structural selection within $\Phi$ cannot produce an empirically valid solution.

\textbf{Condition 2: Empirical Validity.}
The selected hypothesis must satisfy the predictive requirement on the observed training domain:
\begin{equation}
m_{\mathrm{train}}\models f^*
\Longleftrightarrow
\mathbb{E}_{(X,Y)\sim m_{\mathrm{train}}}
\left[
\ell\bigl(f^*(X),Y\bigr)
\right]
\leq
\epsilon.
\end{equation}
This condition follows directly from the feasibility constraint in Eq.(\ref{eq:opt_problem}). In practice, the method must therefore reduce structural complexity without allowing the forecasting error to exceed the prescribed tolerance.

\textbf{Condition 3: Atomic Irreducibility.}
Motivated by the notion of atomicity~\cite{andreka2017universal}, we use the term \emph{atomic} in a model-structural sense. A hypothesis is atomically irreducible under $\preceq$ if none of its proper substructures remains valid on the training domain. Accordingly, a solution $f^*$ to Eq.(\ref{eq:opt_problem}) satisfies
\begin{equation}
\forall f' \preceq f^*,
\quad
f' \neq f^*
\quad\Longrightarrow\quad
m_{\mathrm{train}} \not\models f'.
\end{equation}
To see why, suppose that a proper substructure $f'\preceq f^*$ remains valid on $m_{\mathrm{train}}$. By the strict monotonicity of $\mathcal{C}$ under structural reduction, we obtain $\mathcal{C}(f')<\mathcal{C}(f^*)$, which contradicts the optimality of $f^*$ in Eq.(\ref{eq:opt_problem}). Atomic irreducibility is a necessary property of a minimum-complexity solution under the proposed structural order, but it is not sufficient for global minimum complexity. An irreducible hypothesis may still be more complex than another valid hypothesis that is not one of its substructures.

Taken together, the three properties specify the roles of model capacity, predictive fidelity, and structural compactness under the proposed selection principle. The hypothesis space must first be expressive enough to contain an empirically valid forecaster. The learning procedure must then attain the required forecasting accuracy, after which structural selection removes unnecessary components while preserving empirical validity. This analysis motivates the three-stage design of L-TSF presented in the following section.

\section{Methodology}
\label{sec:methodology}

\begin{figure}[t]
    \centering
    \includegraphics[width=0.99\linewidth]{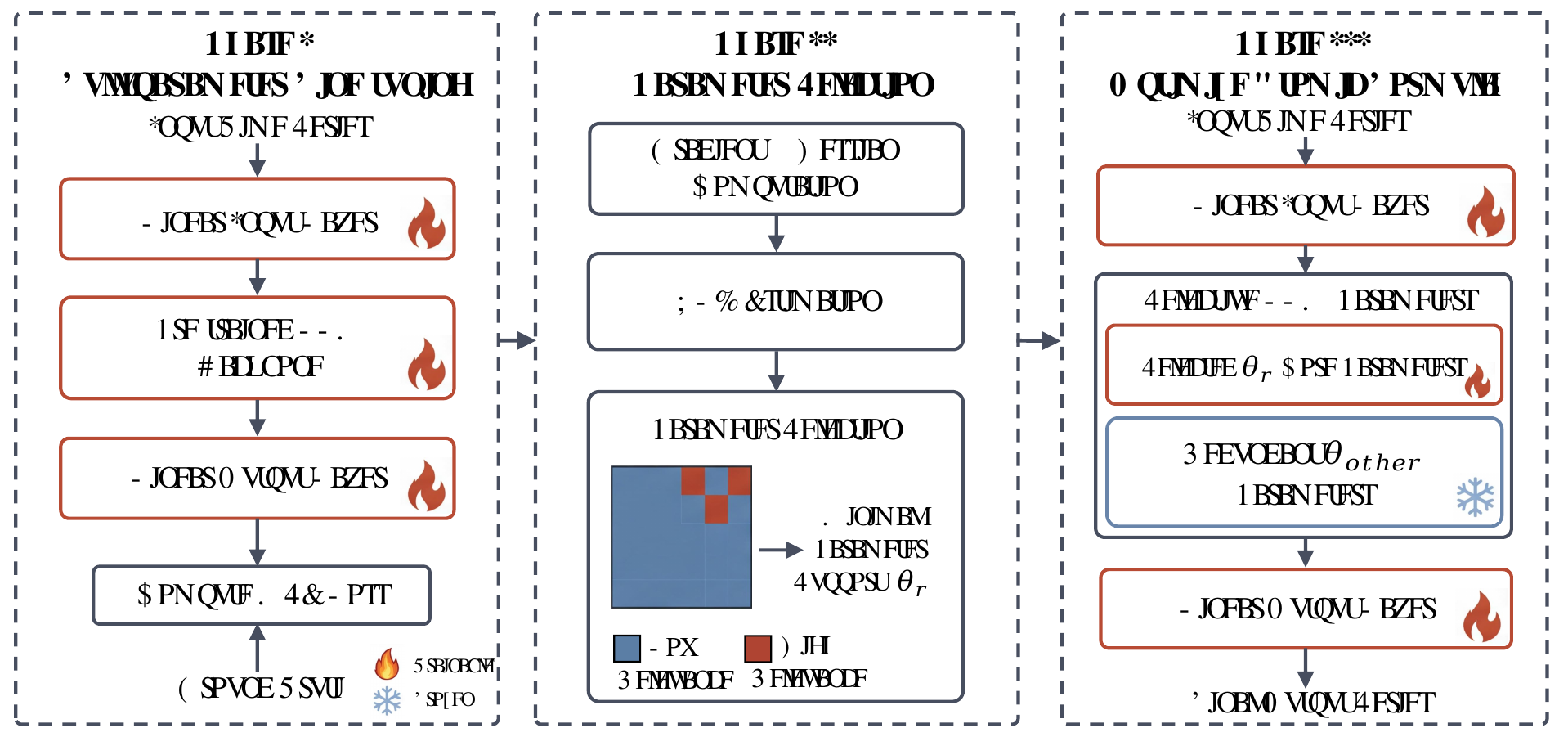}
    \caption{Overall pipeline of L-TSF, motivated by the three
    properties derived from the logical formulation. 
    }
    \label{scheme}
\end{figure}

\paragraph{Overall Pipeline.}
As illustrated in Fig.~\ref{scheme}, L-TSF consists of three phases. In Phase I, we perform full-parameter fine-tuning to adapt a pretrained LLM-based forecasting model to the target TSF dataset. This phase corresponds to the empirical validity requirement discussed in the above Section: the optimization seeks a parameter configuration with low empirical forecasting risk. The pretrained backbone provides a high-capacity initialization, but its capacity alone does not guarantee that the prescribed validity threshold can be reached. In Phase II, we estimate the sensitivity of each backbone parameter using ZLD. ZLD measures how much the empirical loss changes when an individual parameter is set to zero. A small ZLD indicates that the model loss is locally insensitive to ablating that parameter, whereas a large ZLD indicates a stronger local dependence on that parameter. Because ZLD evaluates one parameter at a time, it provides a tractable local proxy for parameter relevance rather than an exact solution to the global minimum-support problem. In Phase III, we freeze the backbone parameters with low normalized ZLD scores and retrain the parameters with high scores together with the input projection and output head. The frozen parameters retain their original values and remain active in the forward computation. This phase, therefore, restricts the trainable adaptation support while preserving the complete forecasting architecture.

\paragraph{Phase I: Full-Parameter Fine-Tuning.}
Let the complete forecasting model be denoted by
$f_{\theta}$, where $\theta=\{\theta_{\mathrm{in}},\theta_{\mathrm{b}},\theta_{\mathrm{out}}\}$. Here, $\theta_{\mathrm{in}}$ denotes the parameters of the input projection, $\theta_{\mathrm{b}}$ denotes the parameters of the pretrained LLM backbone, and $\theta_{\mathrm{out}}$ denotes the parameters of the forecasting output head. Given the training dataset $\mathcal{D}_{\mathrm{train}}=\{(X_j, Y_j)\}_{j=1}^{N}$, Phase I optimizes all model parameters using the mean squared error:
\begin{equation}
\label{eq_phase1_mse}
    \mathcal{L}_{\mathrm{MSE}}(\theta)
    =
    \frac{1}{N}
    {\textstyle \sum_{j=1}^{N}}
    \left\|
    f_{\theta}(X_j)-Y_j
    \right\|_{F}^{2}.
\end{equation}
The Phase-I parameters are obtained by
\begin{equation}
\label{eq_phase1_opt}
\theta^{\mathrm{I}}=\underset{\theta}{\arg\min}\ \mathcal{L}_{\mathrm{MSE}}(\theta).
\end{equation}

The purpose of Phase I is twofold. First, it adapts the pretrained model to the input-output mapping required by the forecasting task. Second, it provides a task-adapted reference point at which the relevance of different backbone parameters can be evaluated. We do not directly use the fully fine-tuned model as the final L-TSF model. Instead, Phase II estimates which backbone parameters are most sensitive to the learned forecasting objective.

\paragraph{Phase II: ZLD-Based Parameter Selection.}
Phase II estimates the task-specific sensitivity of the parameters in the LLM backbone. Let $\theta_{\mathrm{b}}^{\mathrm{I}}=\{\theta_1,\ldots,\theta_P\}$ denote the $N_p$ backbone parameters obtained after Phase I. We use a parameter-selection set $S=\{(X_j,Y_j)\}_{j=1}^{n}$, which is drawn only from the training data. The empirical risk on $S$ is defined
\begin{equation}
\label{eq_empirical_risk_selection}
\widehat{R}_{S}(\theta)=\frac{1}{n}{\textstyle \sum_{j=1}^{N}} \ell\!\left(f_{\theta}(X_j),Y_j\right).
\end{equation}

\paragraph{Exact ZLD Score.}
Let $\theta_{\setminus i}$ denote the parameter configuration obtained by setting the $i$-th backbone parameter $\theta_i$ to zero while leaving all other parameters unchanged. We first define the signed ablation-induced loss difference as: 
\begin{equation}
\label{eq_zld_signed}
    d_i=\widehat{R}_{S}(\theta_{\setminus i})-\widehat{R}_{S}(\theta).
\end{equation}
The ZLD score is the magnitude of this difference:
\begin{equation}
\label{eq_zld_def}
ZLD_i=\left|\widehat{R}_{S}(\theta_{\setminus i})-\widehat{R}_{S}(\theta)\right|=|d_i|.
\end{equation}

ZLD measures local loss sensitivity rather than parameter necessity. A small $ZLD_i$ indicates that ablating $\theta_i$ causes only a small change in the empirical risk. In particular,
\begin{equation}
    \widehat{R}_{S}(\theta_{\setminus i})
    \leq
    \widehat{R}_{S}(\theta)+ZLD_i.
\end{equation}
Therefore, the sufficient condition
\begin{equation}
    \widehat{R}_{S}(\theta)+ZLD_i
    \leq
    \epsilon
\end{equation}
implies that the individually ablated model remains empirically valid under the threshold $\epsilon$.

Conversely, a large $ZLD_i$ indicates that the model is sensitive to ablating $\theta_i$, but it does not by itself establish that the parameter is necessary. The signed quantity $d_i$ determines whether ablation increases or decreases the loss, whereas $ZLD_i$ is used as a direction-independent sensitivity score for parameter ranking.

\paragraph{Efficient Online Approximation.}
Computing Eq.(\ref{eq_zld_def}) exactly for all $N_p$ backbone parameters would require approximately $N_p$ additional ablated model evaluations. This is computationally prohibitive for an LLM backbone. We therefore estimate the ablation-induced loss difference using a second-order Taylor expansion.

At training step $t$, let $\mathcal{B}_t$ be a mini-batch containing $n_b$ samples, and define: 
\begin{equation}
    \widehat{R}_{t}(\theta)
    =
    \frac{1}{n_b}
    {\textstyle \sum_{(X,Y)\in\mathcal{B}_t}} 
    \ell\!\left(
    f_{\theta}(X),Y\right).
\end{equation}
Setting $\theta_i$ to zero corresponds to the coordinate-wise perturbation $\Delta\theta_i=-\theta_i$. Expanding $\widehat{R}_{t}(\theta_{\setminus i})$ around the current parameter configuration gives
\begin{equation}
\label{eq_the2_3}
    \widetilde{d}_{i}^{\,t}
    =
    -
    \frac{\partial \widehat{R}_{t}(\theta)}
    {\partial \theta_i}
    \theta_i
    +
    \frac{1}{2}
    \frac{\partial^{2}\widehat{R}_{t}(\theta)}
    {\partial\theta_i^{2}}
    \theta_i^{2},
\end{equation}
where higher-order remainder terms are omitted. To reduce mini-batch noise, we maintain an exponential moving average of the signed local estimate:
\begin{equation}
\label{eq_zld_ema}
    u_i^{t}
    =
    \alpha u_i^{t-1}
    +
    (1-\alpha)\widetilde{d}_{i}^{\,t},
\end{equation}
where $\alpha\in[0,1)$ is the EMA coefficient
\cite{haynes2012exponential}. The online ZLD estimate is then 
\begin{equation}
    \label{eq_zld}
    ZLD_i^{t}\approx\left|u_i^{t}\right|.
\end{equation}
This approximation relies on two practical assumptions. First, parameter relevance should not change abruptly within the EMA window. Second, the mini-batches used to compute $\widetilde{d}_{i}^{\,t}$ should be representative of the parameter-selection data. In implementation, the diagonal curvature term in Eq.(\ref{eq_the2_3}) is approximated using diagonal Fisher information. This quantity serves as a tractable curvature surrogate and avoids performing an additional forward pass for every individual parameter.

\paragraph{Phase III: Selective Retraining.}
After Phase I converges, we aggregate the online ZLD estimates for all backbone parameters. Because raw score magnitudes may vary across layers, we normalize the scores within each layer. Let $\ell(i)$ denote the layer containing parameter $\theta_i$, and let $\mathcal{N}_{\ell(i)}$ denote the corresponding layer-wise normalization operator:
\begin{equation}
    \label{eq_zld_normalization}
    ZLD_{i}^{\mathrm{norm}}
    =
    \mathcal{N}_{\ell(i)}(ZLD_i).
\end{equation}
The exact normalization rule and the selection protocol for the threshold $\tau$ must be kept fixed across compared methods and reported in the implementation details.

We define the selected parameter index set as
\begin{equation}
    \label{eq_selected_indices}
    \mathcal{I}_{r}
    =
    \left\{
    i
    \ \middle|\
    ZLD_{i}^{\mathrm{norm}}>\tau,
    \quad
    i=1,\ldots,N_p
    \right\}.
\end{equation}
The corresponding selected backbone parameter support is $\theta_{r}=\left\{\theta_i\ \middle|\ i\in\mathcal{I}_{r}\right\}$. We refer to $\theta_r$ as the ZLD-selected support rather than a globally minimal support, because the score evaluates individual parameter ablations and does not model all higher-order interactions among parameters.

Let $\overline{\theta}_{\mathrm{other}}=\left\{\theta_i\ \middle|\ i\notin\mathcal{I}_{r}\right\}$ denote the unselected backbone parameters fixed at their original values. During Phase III, the trainable parameters consist of the input projection $\theta_{\mathrm{in}}$, the output head $\theta_{\mathrm{out}}$, and the selected backbone parameters $\theta_r$. The remaining backbone parameters are frozen. The final optimization objective is
\begin{equation}
\label{eq_optimization}
    \underset{
    \theta_{\mathrm{in}},
    \theta_{\mathrm{out}},
    \theta_r
    }{\min}
    \ 
    \frac{1}{N}
    {\textstyle \sum_{j=1}^{N}} 
    \|
    f_{
    \theta_{\mathrm{in}},
    \theta_{\mathrm{out}},
    \theta_r,
    \overline{\theta}_{\mathrm{other}}
    }(X_j)
    -
    Y_j
    \|_{F}^{2}.
\end{equation}

Phase III restricts task-specific optimization to the parameters that exhibit higher ZLD sensitivity while retaining the complete pretrained architecture in the forward computation. L-TSF should therefore be interpreted as reducing trainable adaptation complexity rather than reducing the total inference-time model size.

\begin{table*}[htbp]
\centering
\small
\setlength{\tabcolsep}{2.5pt}
\resizebox{1\textwidth}{!}{%
\begin{tabular}{l|rr|rr|rr|rr|rr|rr|rr|rr|rr|rr|rr|rr}
\toprule
\textbf{Dataset} & \multicolumn{2}{c}{\textbf{L-TSF}} & \multicolumn{2}{c}{\textbf{AutoTimes}} & \multicolumn{2}{c}{\textbf{LVICL}} & \multicolumn{2}{c}{\textbf{TimeLLM}} & \multicolumn{2}{c}{\textbf{FPT}} & \multicolumn{2}{c}{\textbf{Unitime}} & \multicolumn{2}{c}{\textbf{iTransformer}} & \multicolumn{2}{c}{\textbf{DLinear}} & \multicolumn{2}{c}{\textbf{PatchTST}} & \multicolumn{2}{c}{\textbf{TimesNet}} & \multicolumn{2}{c}{\textbf{TimeMixer++}} & \multicolumn{2}{c}{\textbf{SimpleTM}} \\
~ & \multicolumn{2}{c}{Ours} & \multicolumn{2}{c}{2024} & \multicolumn{2}{c}{2026} & \multicolumn{2}{c}{2024} & \multicolumn{2}{c}{2023} & \multicolumn{2}{c}{2024} & \multicolumn{2}{c}{2023} & \multicolumn{2}{c}{2023} & \multicolumn{2}{c}{2023} & \multicolumn{2}{c}{2023} & \multicolumn{2}{c}{2025} & \multicolumn{2}{c}{2025} \\
~ & \textbf{MSE} & \textbf{MAE} & \textbf{MSE} & \textbf{MAE} & \textbf{MSE} & \textbf{MAE} & \textbf{MSE} & \textbf{MAE} & \textbf{MSE} & \textbf{MAE} & \textbf{MSE} & \textbf{MAE} & \textbf{MSE} & \textbf{MAE} & \textbf{MSE} & \textbf{MAE} & \textbf{MSE} & \textbf{MAE} & \textbf{MSE} & \textbf{MAE} & \textbf{MSE} & \textbf{MAE} & \textbf{MSE} & \textbf{MAE} \\
\midrule
\textbf{ETTh1} & \textbf{0.372} & \textbf{0.403} & 0.389 & 0.422 & \underline{0.381} & 0.412 & 0.408 & 0.424 & 0.428 & 0.426 & 0.442 & 0.448 & 0.438 & 0.450 & 0.423 & 0.437 & 0.413 & 0.430 & 0.488 & 0.452 & 0.411 & 0.421 & 0.403 & \underline{0.410} \\
\textbf{ETTh2} & \textbf{0.319} & \textbf{0.368} & 0.352 & 0.395 & \underline{0.326} & 0.376 & 0.354 & 0.393 & 0.353 & 0.391 & 0.356 & 0.399 & 0.382 & 0.414 & 0.431 & 0.447 & 0.330 & 0.379 & 0.414 & 0.427 & 0.333 & \underline{0.371} & 0.338 & 0.374 \\
\textbf{ETTm1} & \textbf{0.322} & \underline{0.371} & 0.332 & 0.380 & \underline{0.328} & 0.378 & 0.350 & 0.378 & 0.366 & 0.382 & 0.375 & 0.403 & 0.370 & 0.399 & 0.357 & 0.379 & 0.351 & 0.381 & 0.400 & 0.406 & 0.360 & \textbf{0.369} & 0.363 & 0.378 \\
\textbf{ETTm2} & \textbf{0.235} & \textbf{0.299} & 0.243 & 0.310 & \underline{0.239} & \underline{0.306} & 0.254 & 0.314 & 0.265 & 0.315 & 0.277 & 0.329 & 0.272 & 0.331 & 0.267 & 0.334 & 0.255 & 0.315 & 0.291 & 0.333 & 0.264 & 0.313 & 0.264 & 0.308 \\
\textbf{ECL} & \textbf{0.153} & \textbf{0.242} & 0.159 & 0.253 & \underline{0.158} & \underline{0.248} & 0.159 & 0.253 & 0.167 & 0.263 & 0.216 & 0.304 & 0.177 & 0.268 & 0.177 & 0.274 & 0.159 & 0.253 & 0.193 & 0.295 & 0.161 & \underline{0.248} & \underline{0.158} & \underline{0.248} \\
\textbf{Weather} & \textbf{0.218} & \underline{0.258} & 0.235 & 0.273 & 0.222 & 0.262 & 0.225 & \underline{0.258} & 0.236 & 0.271 & 0.248 & 0.275 & 0.238 & 0.273 & 0.240 & 0.300 & 0.225 & 0.264 & 0.259 & 0.286 & \underline{0.220} & \textbf{0.256} & 0.236 & 0.265 \\
\textbf{Traffic} & \textbf{0.362} & \textbf{0.254} & 0.374 & 0.264 & \underline{0.370} & \underline{0.260} & 0.388 & 0.264 & 0.414 & 0.294 & 0.429 & 0.304 & 0.379 & 0.272 & 0.434 & 0.295 & 0.391 & 0.264 & 0.620 & 0.329 & 0.409 & \underline{0.260} & 0.422 & 0.276 \\
\bottomrule
\end{tabular}
}
\caption{Long-term forecasting results averaged from four prediction lengths $\in$ \{96, 192, 336, 720\}. Detailed results are in the Appendix. Most results of other methods derive from \protect\cite{liu2024autotimes} and \protect\cite{zhang2026enhancing}. The look-back window is selected from \{36, 96, 192, 336, 512, 672, 720\} to report the best results.}
\label{tab_long_res_avg}
\end{table*}

\begin{table}[t]
\centering
\resizebox{0.99\linewidth}{!}{%
\begin{tabular}{llcccccccc}
\toprule
\textbf{Scenario} & \textbf{Category}& \textbf{L-TSF} & AutoTimes & LVICL & TimeLLM & FPT & DLinear & PatchTST & TimesNet \\
\midrule
{Year} & SMAPE & \textbf{13.056} & 13.319 & \underline{13.101} & 13.419 & 13.531 & 13.866 & 13.517 & 13.394 \\
 & MASE & \textbf{2.982} & 2.993 & \underline{2.988} & 3.005 & 3.015 & 3.006 & 3.031 & 3.004 \\
 & OWA & \textbf{0.773} & 0.784 & \underline{0.775} & 0.789 & 0.793 & 0.802 & 0.795 & 0.787 \\
\midrule
{Quarter} & SMAPE & \underline{10.012} & 10.101 & \textbf{10.010} & 10.110 & 10.177 & 10.689 & 10.847 & 10.101 \\
 & MASE & \textbf{1.167} & 1.182 & \underline{1.170} & 1.178 & 1.194 & 1.294 & 1.315 & 1.183 \\
 & OWA & \textbf{0.881} & 0.890 & \underline{0.882} & 0.889 & 0.897 & 0.957 & 0.972 & 0.890 \\
\midrule
{Month} & SMAPE & \textbf{12.301} & 12.710 & \underline{12.321} & 12.980 & 12.894 & 13.372 & 14.584 & 12.866 \\
 & MASE & \textbf{0.930} & \underline{0.934} & \underline{0.934} & 0.963 & 0.956 & 1.014 & 1.169 & 0.964 \\
 & OWA & \textbf{0.864} & 0.880 & \underline{0.867} & 0.903 & 0.897 & 0.940 & 1.055 & 0.894 \\
\midrule
{Others} & SMAPE & \textbf{4.681} & 4.843 & \underline{4.751} & 4.795 & 4.940 & 4.894 & 6.184 & 4.982 \\
 & MASE & \textbf{3.101} & 3.277 & \underline{3.127} & 3.178 & 3.228 & 3.358 & 4.818 & 3.323 \\
 & OWA & \textbf{0.982} & 1.026 & \underline{0.994} & 1.006 & 1.029 & 1.044 & 1.140 & 1.048 \\
\midrule
{AVERAGE} & SMAPE & \textbf{11.544} & 11.831 & \underline{11.567} & 11.983 & 11.991 & 12.418 & 13.022 & 11.930 \\
 & MASE & \textbf{1.567} & 1.585 & \underline{1.573} & 1.595 & 1.600 & 1.656 & 1.814 & 1.597 \\
 & OWA & \textbf{0.835} & 0.850 & \underline{0.838} & 0.859 & 0.861 & 0.891 & 0.954 & 0.867 \\
\bottomrule
\end{tabular}
}%
\caption{Full results for the short-term forecasting task. All results of other methods derive from \protect\cite{liu2024autotimes} and \protect\cite{zhang2026enhancing}.}
\label{tab_short_res}
\end{table}

\begin{table}[t]
\centering
\resizebox{0.99\linewidth}{!}{%
\small
\setlength{\tabcolsep}{7pt}
\renewcommand{\arraystretch}{1.15}
\begin{tabular}{llcccccccc}
\toprule
\textbf{Scenario} & \textbf{Category} & \textbf{L-TSF}& LVICL & AutoTimes & FPT & DLinear & PatchTST & TimesNet & FEDformer \\
\midrule
M4→M3 & Year 
& \textbf{15.01} & \underline{15.11} & 15.71 & 16.42 & 17.43 & 15.99 & 18.75 & 16.00 \\
& Quarter 
& \textbf{9.30} & 9.45 & \underline{9.35} & 10.13 & 9.74 & 9.62 & 12.26 & 9.48 \\
& Month 
& \textbf{13.76} & 13.98 & \underline{14.06} & 14.10 & 15.65 & 14.71 & 14.01 & 15.12 \\
& Others 
& \textbf{4.76} & 5.59 & 5.79 & \underline{4.81} & 6.81 & 9.44 & 6.88 & 8.94 \\
& Average 
& \textbf{12.38} & \underline{12.60} & 12.75 & 13.06 & 14.03 & 13.39 & 14.17 & 13.53 \\
\midrule
M3→M4 & Year
& \textbf{13.651} & \underline{13.721} & 13.728 & 13.740 & 14.193 & 13.966 & 15.655 & 13.887 \\
& Quarter
& \textbf{10.712} & \underline{10.734} & 10.742 & 10.787 & 18.856 & 10.929 & 11.877 & 11.513 \\
& Month
& \textbf{14.551} & \underline{14.560} & 14.558 & 14.630 & 14.765 & 14.664 & 16.165 & 18.154 \\
& Others
& \textbf{6.219} & \underline{6.224} & 6.259 & 7.081 & 9.194 & 7.087 & 6.863 & 7.529 \\
& Average
& \textbf{13.006} & \underline{13.032} & 13.036 & 13.125 & 15.337 & 13.228 & 14.553 & 15.047 \\
\bottomrule
\end{tabular}
}  
\caption{Full results for the zero-shot task. All results of other methods derive from \protect\cite{liu2024autotimes} and \protect\cite{zhang2026enhancing}. SMAPE is adopted as the metric.}
\label{tab_zero_res}
\end{table}

\begin{figure}[t]
    \centering
    \subfloat[]{\includegraphics[width=0.48\linewidth]{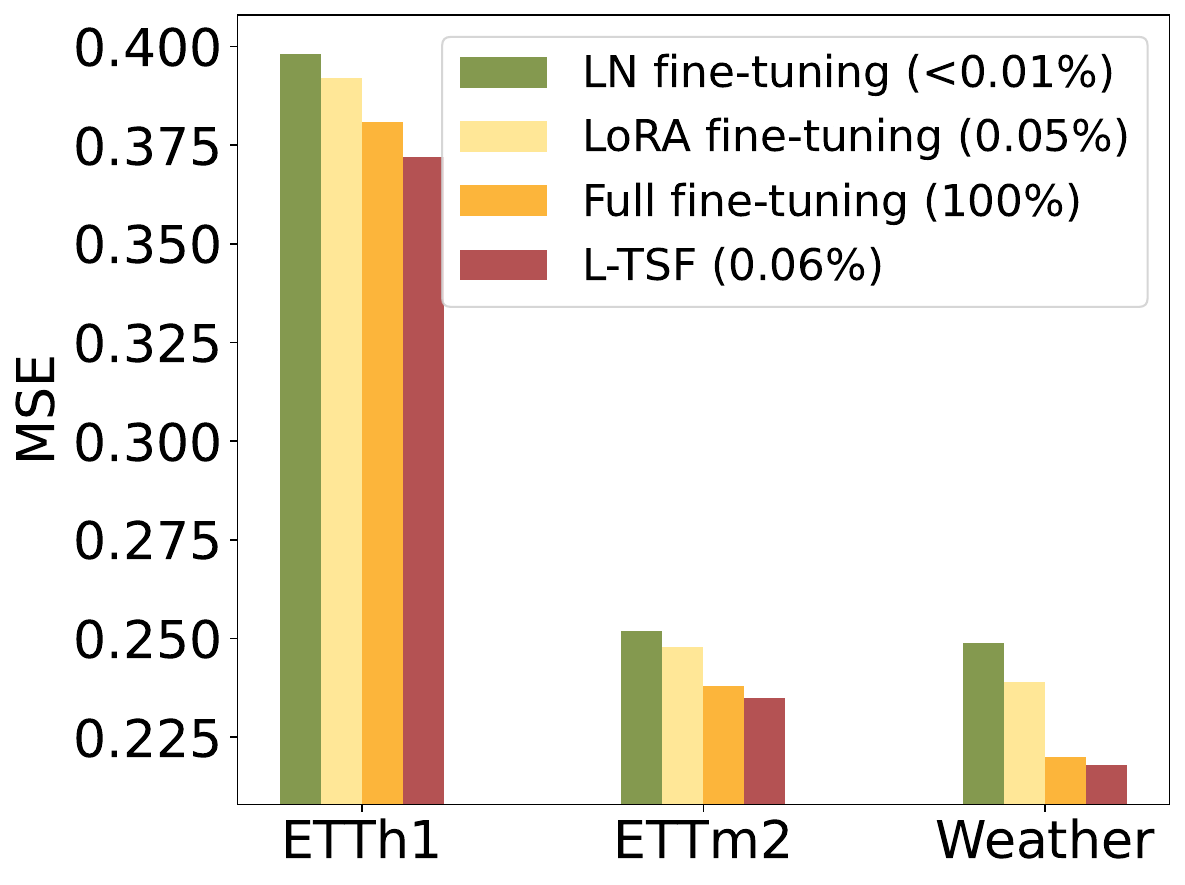}%
    \label{img_update}}
    \hfil
    \subfloat[]{\includegraphics[width=0.48\linewidth]{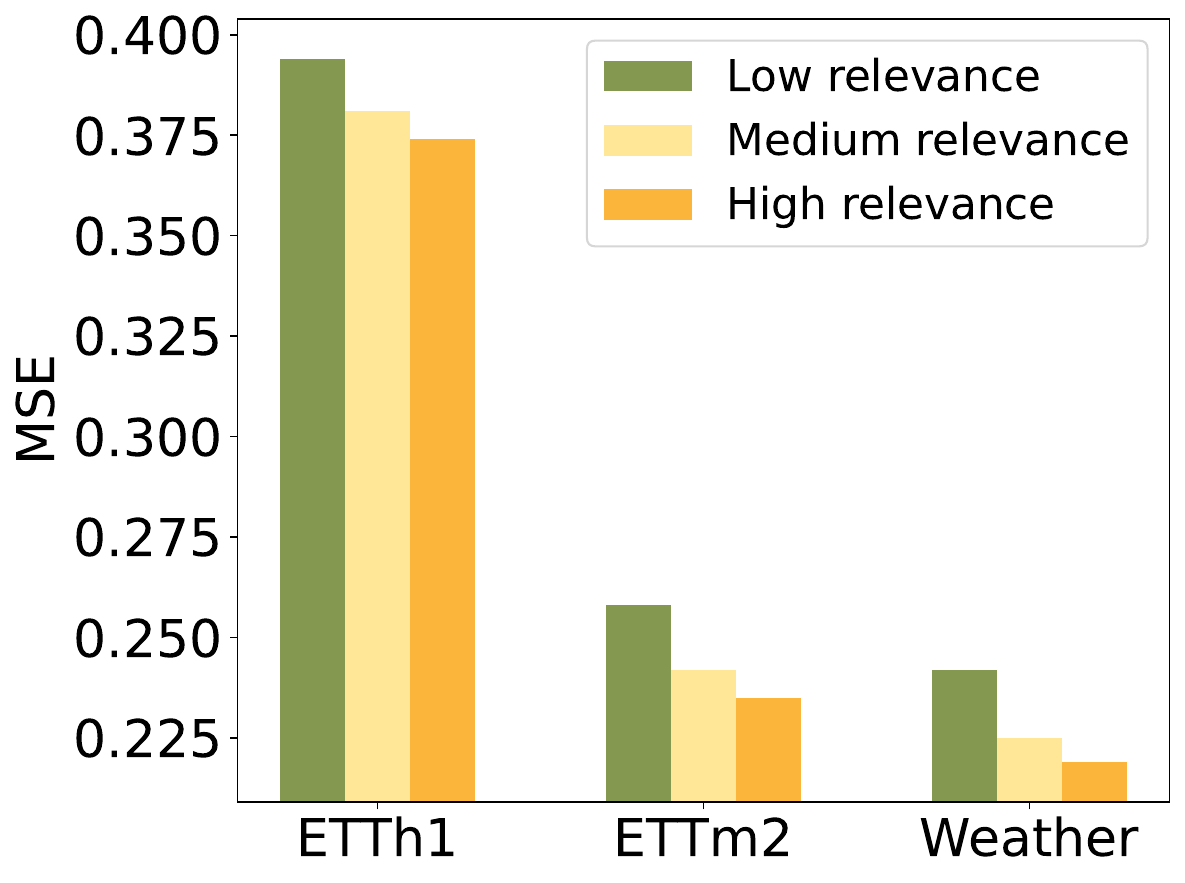}%
    \label{img_rele}}
    \hfil
    \caption{(a) Comparison of the performance of different parameter-tuning methods. The percentage following each method indicates the proportion of trainable parameters relative to the total parameters in the LLM. (b) Comparison of model predictive performance after training parameters with different forecasting relevance levels.}
    \label{fig_fuse1}
\end{figure}

\section{Experiments}
In this section, we conduct extensive experiments on various time-series forecasting benchmarks to evaluate the effectiveness of L-TSF. Due to space limitations, additional experiments, including prediction visualizations, comparisons of different averaging strategies, and full forecasting results, are provided in the Appendix.

\subsection{Experimental Settings}
\paragraph{Datasets} To evaluate the proposed method, we conduct long-term forecasting experiments on a collection of seven real-world datasets from various domains, including ECL, the ETT series (h1, h2, m1, m2), Traffic, and Weather. For the short-term forecasting tasks, we specifically adopt the M4 dataset, a benchmark which is widely used in recent LLM4TSF studies \cite{liu2024autotimes,liu2025calf,jin2024time}. Regarding the zero-shot evaluation settings, following the procedures outlined by AutoTimes \cite{liu2024autotimes}, we use the data from the M3 and M4 datasets. The proportions for the train–validation–test data splits are kept consistent with the standard settings used in \cite{liu2023itransformer,liu2024autotimes}.

\paragraph{Baselines} We compare against TSF models, ranging from conventional deep learning baselines (PatchTST \cite{PatchTST}, DLinear \cite{DLinear}, Fedformer \cite{fedformer}, TimesNet \cite{Timesnet}, SimpleTM \cite{chen2025simpletm}, TimeMixer++ \cite{wang2025timemixer++} and iTransformer \cite{liu2023itransformer}) to LLM-based approaches (TIME-LLM \cite{jin2024time}, AutoTimes \cite{liu2024autotimes}, UniTime \cite{liu2024unitime}, LVICL \cite{zhang2026enhancing}, and FPT \cite{zhou2023one}).

\paragraph{Implementation Details} All experiments are implemented in PyTorch on NVIDIA A100-80G GPUs. We adopt the Adam optimizer \cite{kingma2014adam} with initial learning rates selected from \{1e-5, 3e-5, 5e-5, 7e-5, 9e-5\}, and use MSE as the loss function. For ETT, Weather, ECL, and Traffic, we use a look-back length of 672; for M3 and M4, the look-back length equals twice the forecast horizon. The EMA parameter $\alpha$ is set to 0.8, and the threshold $\tau$ in Eq.(\ref{eq_selected_indices}) is set to 0.95. The rationality of these settings is validated via parameter sensitivity experiments in the Appendix. We employ LLaMA-7B \cite{touvron2023llama} as the backbone, with results on other LLMs provided in Table \ref{tab_gen_res} to demonstrate robustness. The batch size is selected from \{192, 256, 1024, 2048\}. Training is performed for at most 40 epochs, with early stopping when the validation loss fails to decrease for three consecutive checks.

\subsection{Main Results}
In this subsection, we evaluate our method on standard TSF benchmark datasets. Specifically, we compare our method with other approaches under three standard settings: 1) long-term forecasting; 2) short-term forecasting; and 3) zero-shot evaluation. These settings follow \cite{liu2024autotimes} and \cite{zhang2026enhancing}. The results of the three experiments are reported in Table \ref{tab_long_res_avg}, Table \ref{tab_short_res}, and Table \ref{tab_zero_res}, respectively. All results are averaged over five runs with different random seeds. In the tables, the best results are highlighted in bold, and the second-best results are underlined. The results show that our method outperforms LLM4TSF approaches on most datasets and under most settings.

\begin{figure}[t]
    \centering
    \includegraphics[width=0.7\linewidth]{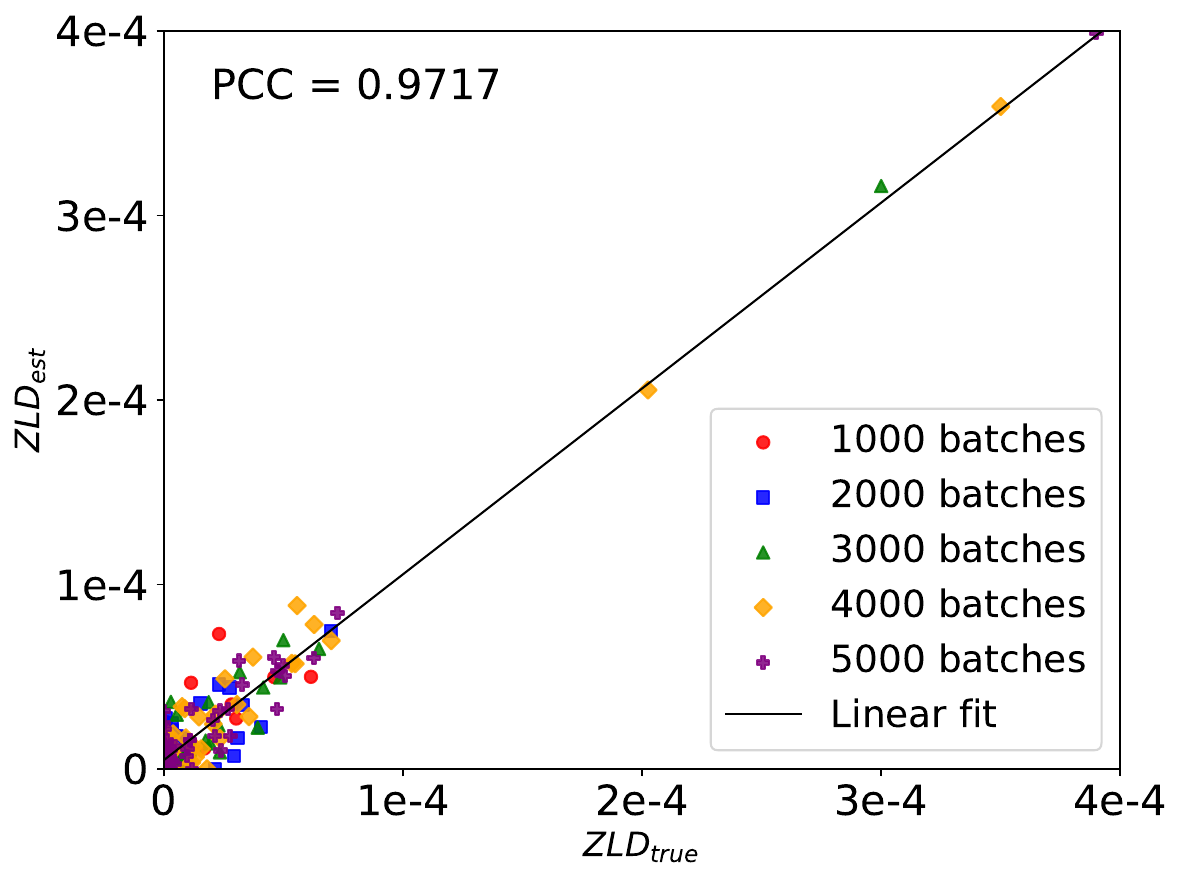}
    \caption{Comparison of the ZLD calculated using the definition with the estimated ZLD. The black line is the fitted line of all points.}
    \label{img_eulr}
\end{figure}

\subsection{Mechanism Validation}
In this subsection, we empirically validate the key components of the proposed framework. Specifically, we examine the quality of ZLD estimation, compare L-TSF with alternative parameter tuning strategies, study the effect of relevance-based training, and evaluate the sensitivity of the key hyperparameters. Together, these experiments provide support for the design of the proposed mechanism.

\paragraph{Validation of ZLD Estimation}
To empirically validate the effectiveness of the estimated ZLD, we compare the ZLD computed from the definition (Eq.(\ref{eq_zld_def})) with the ZLD estimated from Eq.\ref{eq_zld}. Specifically, we set the batch size to 192 and train T-TSF on multiple datasets. After the 1000th, 2000th, 3000th, 4000th, and 5000th training batches, we randomly sample 50 parameters, respectively. For each parameter, we estimate its ZLD based on Eq.\ref{eq_zld} (denoted as $Z_{est}$) and compute its true ZLD from the definition (denoted as $Z_{true}$). Each pair $(Z_{true}, Z_{est})$ is treated as a coordinate point and visualized in Fig.\ref{img_eulr}. The results show that these points are distributed around the line $Z_{true}=Z_{est}$, and the Pearson correlation coefficient (PCC) \cite{sedgwick2012pearson} between $Z_{true}$ and $Z_{est}$ reaches 0.9717. PCC is a commonly used measure of the correlation between two variables. Its values range from $[-1,1]$, with values closer to 1 indicating stronger linear correlation \cite{sedgwick2012pearson}. These findings demonstrate a strong linear correlation between $Z_{true}$ and $Z_{est}$, thereby providing solid empirical support for the proposed ZLD estimation method. Meanwhile, we can observe from the figure that most points exhibit ZLD values close to 0, indicating that the majority of parameters have weak relevance to the forecasting task.

\paragraph{Comparison of Parameter Tuning Strategies}
Essentially, L-TSF is a new parameter-tuning method for LLM4TSF. To demonstrate the advantages of this method, we compares L-TSF with three currently popular parameter-tuning approaches for LLM4TSF. These three methods are: 1) fine-tuning only the Layer Normalization layers (LN fine-tuning); 2) LoRA fine-tuning; 3) full fine-tuning. We conducted comparative experiments on multiple datasets, and the results are shown in Fig.\ref{img_update}. The results show the average MSE for four prediction lengths (96, 192, 336, and 720). The figure also indicates the proportion of trainable parameters in the LLM for each tuning method. As can be seen, L-TSF not only significantly outperforms the other three parameter-tuning approaches but also maintains a relatively low proportion of trainable parameters.

\paragraph{Relevance-Based Training}
We empirically validate that parameters identified as relevant to the forecasting task indeed contribute effectively to training. Specifically, we first randomly select an equal proportion (~0.6\%) of parameters from groups with different forecasting relevance levels (low, medium, and high). Then, set these three sets of parameters as trainable parameters in the LLM, respectively, and train the model. The experimental results are shown in Fig.\ref{img_rele}, presenting the average MSE across four forecasting horizons (96, 192, 336, and 720). As can be seen, the higher the relevance of the trained parameters to the forecasting task, the better the model's final predictive performance.

\begin{figure}[t]
    \centering
    \subfloat[]{\includegraphics[width=0.48\linewidth]{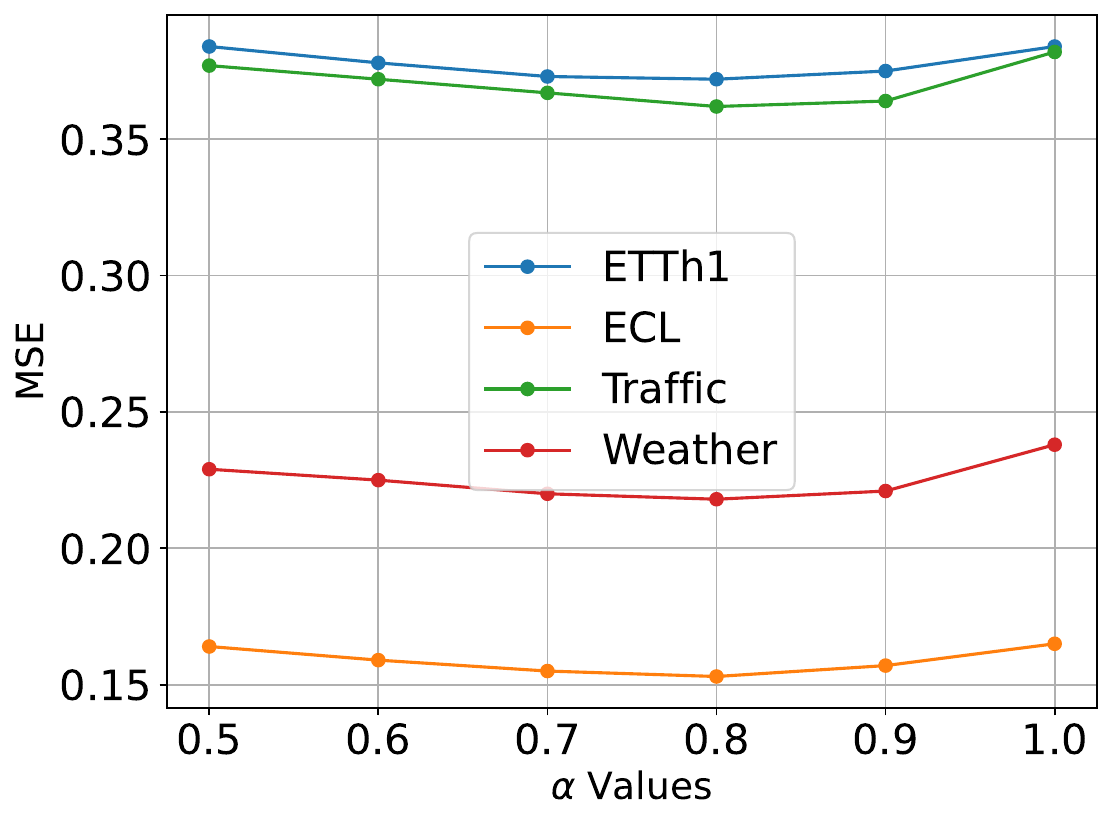}%
    \label{fig_hsa1}}
    \hfil
    \subfloat[]{\includegraphics[width=0.48\linewidth]{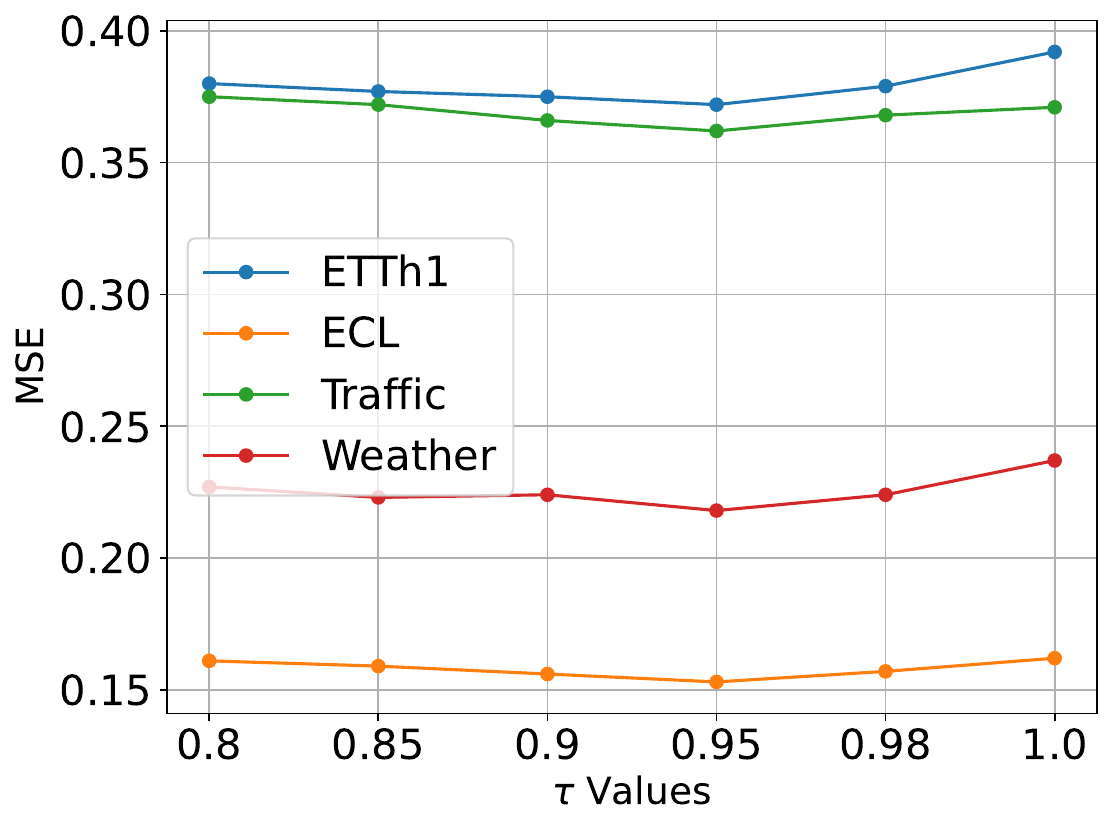}%
    \label{fig_hsa2}}
    \hfil
    \caption{Sensitivity Analysis for (a) $\alpha$ and (b) $\tau$.}
    \label{fig_abl}
\end{figure}

\paragraph{Hyperparameter Sensitivity Analysis}
\label{app_exp1}
Two key hyperparameters are involved: $\alpha$ in Eq.(\ref{eq_zld_ema}), which controls the contribution of the ZLD computed from the current mini-batch to the overall ZLD estimate, and $\tau$ in Eq.(\ref{eq_selected_indices}), which selects the parameter groups most relevant to forecasting. We conduct sensitivity analyses, as shown in Fig.~\ref{fig_abl}. The best performance is achieved with $\alpha=0.8$ and $\tau=0.95$.

\section{Conclusion}

This paper introduces a logic-inspired perspective on TSF and proposes L-TSF based on three design properties: Syntactic Expressiveness, Empirical Validity, and Atomic Irreducibility. L-TSF combines full-parameter adaptation, ZLD-based parameter selection, and selective retraining to restrict task-specific adaptation. Experiments demonstrate the effectiveness of the proposed framework on various benchmarks.

\bibliography{aaai2027}

\end{document}